\pdfoutput=1
\documentclass{article}
\usepackage{microtype}
\usepackage{graphicx}
\usepackage{booktabs}
\usepackage{hyperref}

\usepackage[preprint]{icml2027}
\usepackage{amsmath}
\usepackage{amssymb}
\usepackage{mathtools}
\usepackage{xspace}
\usepackage{tikz}
\usetikzlibrary{arrows.meta,positioning}
\usepackage[capitalize,noabbrev]{cleveref}

\newcommand{\vlang}{\ensuremath{\mathbf{u}}\xspace}       
\newcommand{\talker}{talker\xspace}
\newcommand{\dec}{decoder\xspace}

\icmltitlerunning{Easy to Reconstruct, Hard to Generate}

\begin{document}
\twocolumn[
  \icmltitle{Easy to Reconstruct, Hard to Generate:\\
    Measuring the Writability of Speech Generation Targets}
  \icmlsetsymbol{equal}{*}
  \begin{icmlauthorlist}
    \icmlauthor{Jie Jin}{adv}
    \icmlauthor{Ziyin Ma}{zjucs}
    \icmlauthor{Min Yin}{zjufd}
    \icmlauthor{Jinyu Chen}{uva}
    \icmlauthor{Haigang Song}{adv}
    \icmlauthor{Zhaoyi Zhang}{adv}
    \icmlauthor{Shude Yang}{adv}
    \icmlauthor{Yu Yao}{usyd}
  \end{icmlauthorlist}
  \icmlaffiliation{adv}{Adventists AI}
  \icmlaffiliation{zjucs}{College of Computer Science and Technology, Zhejiang University, Hangzhou, China}
  \icmlaffiliation{zjufd}{Future Design Lab, ZJU Yangtze Delta Region Institute, Zhejiang University, China}
  \icmlaffiliation{uva}{University of Virginia, Charlottesville, VA, USA}
  \icmlaffiliation{usyd}{The University of Sydney, Sydney, Australia}
  \icmlcorrespondingauthor{Jie Jin}{adventists.ai}
  \icmlkeywords{speech generation, spoken dialogue, speech representations, audio LLM}
  \vskip 0.3in
]
\printAffiliationsAndNotice{}

\begin{abstract}
Speech generators are usually built on representations chosen for how faithfully they \emph{reconstruct} audio: acoustic codec tokens or semantic speech tokens. We argue for a second criterion: how close a generator trained under a fixed budget gets to the representation's own reconstruction reference, which we call \emph{writability}. We train the same 350M autoregressive \talker, with the same data, architecture, steps and audio exposure, to write ten targets. With reconstruction references within 0.4 CER points, the writability gap on long Chinese and English replies is +0.4--0.8 points for the audio encoder space of a speech LLM (before or after its projector), +1.9 for semantic S3 tokens at a matching frame rate, and +2.9 for codec tokens, across two training seeds. Discreteness accounts for a large part of the codec's gap: regressing the continuous latent of the same codec, rendered by the same decoder, lowers it to +0.9--1.2, though independent recognisers still place it behind the encoder spaces. Continuity is not sufficient either: off-the-shelf Whisper features are as hard as semantic tokens (+2.2), whereas two encoders initialised from the same Whisper model and then trained inside audio LLMs, Qwen2-Audio and Kimi-Audio, are as easy to write as ours (+0.4 and +0.8). Fine-tuning Whisper on in-domain transcription roughly halves its gap whether it is read by its own decoder (+1.0) or by an LLM (+0.7); the difference between readers is within run-to-run variation. On short read sentences only the token targets stay clearly behind, and in a listening test the codec path is rated least natural. We then describe a full-duplex system that speaks in a speech LLM's own audio-input embedding: a 350M \talker writes it (2.6\% CER), a streaming \dec renders it with a prompted voice, the same frozen LLM reads its own output without re-encoding audio, and first audio arrives in 0.24\,s on one H100.
\end{abstract}

\section{Introduction}
\label{sec:intro}
Every speech generator first commits to a representation to write. Today's choices come from the reconstruction side: neural codec tokens that re-synthesise audio with high fidelity~\citep{defossez2024moshi,qwen3tts2026}, or semantic speech tokens distilled from ASR-style supervision~\citep{du2024cosyvoice2,du2025cosyvoice3}. Spoken dialogue systems inherit this split: they \emph{listen} through a continuous encoder trained for understanding and \emph{speak} through a separate token space trained for reconstruction~\citep{xu2025qwen25omni,qwen3omni2025}. In image generation it is now recognised that the latent that reconstructs best is not the easiest to generate, and that spaces of pretrained understanding encoders can be better targets~\citep{yu2025repa,zheng2025rae}. For speech this tension has been noted for individual tokenizers~\citep{wang2025tadicodec}, but not measured across target families with one generator and one budget.

We measure it, and reconstruction and generation come apart. Under a matched budget, a \talker that writes Qwen3-TTS codec tokens ends 2.9 CER points above what the codec itself reaches when re-encoding the teacher's speech, while a \talker that writes a speech LLM's audio encoder space ends within 0.4--0.8 points of its own reference, although the codec is the better reconstructor (\cref{sec:exp-codec}). We call this property \emph{writability}: how close a generator trained under a fixed budget gets to the representation's own reconstruction reference.

Our central finding is that \textbf{writability depends on both the form and the origin of a target: continuous targets are far easier to write than discrete tokens, and speech-LLM encoder spaces are the most robustly writable}. We test it as a ladder of targets, all written by the same 350M \talker on the same training items and 40k steps and rendered by the same decoder where applicable (\cref{tab:ladder}). The ordering \emph{speech-LLM encoder space} $<$ \emph{semantic tokens} $<$ \emph{codec tokens} holds across two seeds and under independent recognisers in Chinese and English (in Japanese the references are too noisy to compare; \cref{app:indep}), and several obvious explanations do not account for it. It is not reconstruction quality, because the references are within 0.4 points. It is not frame rate, because S3 tokens grouped to a matching 6.25\,Hz remain far behind. It is not slow convergence within our budget: the codec \talker trails at every checkpoint, and tripling the budget (one seed) does not narrow the gap. It is not a quirk of the LLM input layer, because the encoder output before the projector is as writable as the embedding after it. Discreteness is a large part of it: regressing the continuous latent of the same codec, rendered by the same decoder, removes two thirds of its gap (+0.9--1.2 instead of +2.9), although independent recognisers still place this latent behind the encoder spaces.

Is every continuous representation writable, then? No: off-the-shelf Whisper-large-v3 features are as hard to write as semantic tokens. The Qwen2-Audio~\citep{chu2024qwen2audio} and Kimi-Audio~\citep{kimiaudio2025} encoders, from two developers, start from the same Whisper weights but are then trained inside an audio LLM, and both become as writable as our own encoder space. A controlled fine-tune from the same Whisper weights and data tests whether the LLM reader is responsible, and does not establish it: in-domain transcription training roughly halves Whisper's gap with either reader (+1.03 with its own decoder, +0.66 with an LLM), and over two runs per reader the difference is within run-to-run variation.

Among writable targets, a speech LLM's own input space has a property the others lack: the LLM can read it. We turn this into a deployed full-duplex system. A 32B speech LLM speaks in its own audio-input embedding \vlang (6.5 vectors/s), a $\approx$350M \talker writes \vlang from the reply text, a streaming \dec built on an unmodified open TTS diffusion model renders it with a prompted voice (\cref{sec:exp-recon}), and the same frozen LLM reads the generated \vlang directly, as accurately as \vlang from real recordings (\cref{sec:exp-loop}). The \talker reaches 2.6\% CER on long replies, between a 4B and a 32B \talker (\cref{sec:exp-scale}), follows paralinguistic tags (\cref{sec:exp-para}), and the whole system produces first audio in about 0.24\,s on one H100 (\cref{sec:exp-system}). These system results are demonstrations, not comparative claims.

\paragraph{Contributions.} (1) We propose writability, the gap between a generator and its target's own reconstruction reference under a fixed budget, as a criterion to report next to reconstruction for any speech generation target, and give its first controlled measurement: ten targets under matched data, architecture, steps and audio exposure. (2) We show that speech-LLM encoder spaces are much more writable than codec and semantic tokens; that reconstruction quality, frame rate, slower convergence within the budget and the LLM input layer do not explain the gap, while discreteness explains half to two thirds of the codec's; and, with two encoder pairs from two developers and a controlled fine-tune, that off-the-shelf Whisper is a continuous exception which in-domain transcription training largely removes, with no established extra effect of an LLM reader. (3) We release a full-duplex system that speaks in its LLM's own input space, with a 350M \talker, a listen--speak loop without audio re-encoding, and 0.24\,s first audio.

\section{Related Work}
\label{sec:related}

\paragraph{Spoken dialogue models.}
Thinker--talker designs feed a continuous audio encoder into the LLM and generate speech with a separate talker over discrete codec tokens~\citep{xu2025qwen25omni,qwen3omni2025}; LLaMA-Omni and Freeze-Omni attach speech decoders to a frozen or lightly tuned LLM~\citep{fang2024llamaomni,wang2024freezeomni}; GLM-4-Voice and Mini-Omni generate interleaved text and speech tokens~\citep{zeng2024glm4voice,xie2024miniomni}. Moshi is symmetric, listening and speaking in the same neural-codec token space with an inner text monologue~\citep{defossez2024moshi}. StepAudio~3 Realtime feeds its own generated speech back into the model's audio stream~\citep{stepaudio3realtime2026}. In all of these the model \emph{speaks} a different representation from the one it \emph{understands}, or both are acoustic codes; we generate the LLM's own audio-input embedding.

\paragraph{Continuous and low-frame-rate speech generation.}
Autoregressive generation of continuous acoustic frames avoids quantization: MELLE predicts mel frames with a regression and variational objective~\citep{meng2024melle}, CALM models continuous latents with a consistency head~\citep{rouard2025calm}, and VibeVoice uses a 7.5\,Hz continuous tokenizer with a diffusion head~\citep{peng2025vibevoice}. Our \talker follows the continuous line (per-frame flow-matching head, \citealp{lipman2023flow}) but its target is a 6.5\,Hz \emph{understanding} representation rather than an acoustic latent, and timbre is supplied downstream by the \dec.

\paragraph{Understanding representations as generation targets.}
In vision, REPA aligns a diffusion transformer with a frozen self-supervised encoder~\citep{yu2025repa} and RAE replaces the VAE latent with one~\citep{zheng2025rae}. In speech, WavCube compresses a self-supervised encoder into a continuous latent for diffusion TTS~\citep{yang2026wavcube}. TaDiCodec narrows the reconstruction--generation gap of speech tokenizers with a 6.25\,Hz tokenizer whose decoder also reads the text~\citep{wang2025tadicodec}; without the text its tokens are unintelligible (\cref{app:tadi}). We measure how far a small autoregressive generator ends from each target's own reference under a matched budget, for targets decoded without text. Discreteness matters (a codec's continuous latent is far easier to write than its tokens), frame rate matters (S3 tokens at 25\,Hz collapse into repetitions), and not every continuous encoder space is easy: off-the-shelf Whisper is not, while encoders trained inside audio LLMs and Whisper fine-tuned in-domain are.

\paragraph{Models as judges of speech.}
Audio LLMs and specialised classifiers are widely used to score generated speech~\citep{ma2024emotion2vec,yosha2025whistress,gong2021ast,wang2023campp}. Using the same model as generator signal and judge risks circular evaluation; we therefore report external judges, independent recognisers and a listening test next to the listener's own judgements.

\begin{figure}[t]
\centering
\resizebox{\columnwidth}{!}{%
\begin{tikzpicture}[font=\footnotesize, >={Stealth[length=2mm]},
  box/.style={draw, rounded corners=2pt, minimum height=8mm, minimum width=22mm, align=center, fill=gray!10},
  ubox/.style={draw, rounded corners=2pt, minimum height=8mm, minimum width=20mm, align=center, fill=yellow!25}]
\node (sp) at (0,0) {speech};
\node[box] (ear) at (2.6,0) {\textbf{ear}\\[-1pt]{\scriptsize encoder + projector}};
\node[ubox] (u) at (5.6,0) {\vlang\\[-1pt]{\scriptsize 6.5\,Hz $\times$ 5120}};
\node[box] (llm) at (8.9,0) {thinker LLM\\[-1pt]{\scriptsize frozen reader}};
\node[box] (tk) at (4.4,-2.2) {\textbf{talker}\\[-1pt]{\scriptsize $\approx$350M}};
\node[box] (dec) at (9.6,-2.2) {\textbf{decoder}\\[-1pt]{\scriptsize adapter + DiT + vocoder}};
\node (out) at (12.4,-2.2) {speech};
\node (vp) at (9.6,-3.5) {\scriptsize voice prompt};
\draw[->] (sp) -- (ear); \draw[->] (ear) -- (u); \draw[->] (u) -- (llm);
\draw[->] (llm.south west) -- node[left, pos=0.45]{\scriptsize reply text\,} (tk.north east);
\draw[->, blue] (tk) -- node[below]{\scriptsize generated \vlang} coordinate[pos=0.5] (gm) (dec);
\draw[->] (dec) -- (out); \draw[->] (vp) -- (dec);
\draw[->, dashed, blue] (gm) -- node[right, pos=0.5]{\scriptsize\,read back} (llm.south);
\end{tikzpicture}}
\caption{Overview. The \emph{ear} (frozen speech encoder and audio projector of a speech LLM) maps speech to the listener-space stream \vlang. The \talker writes \vlang from the thinker's reply text, word-level sound-event marks, and the previous turn; the \dec renders \vlang to audio with a separate voice prompt; the frozen LLM can read generated \vlang directly, closing the loop.}
\label{fig:arch}
\end{figure}
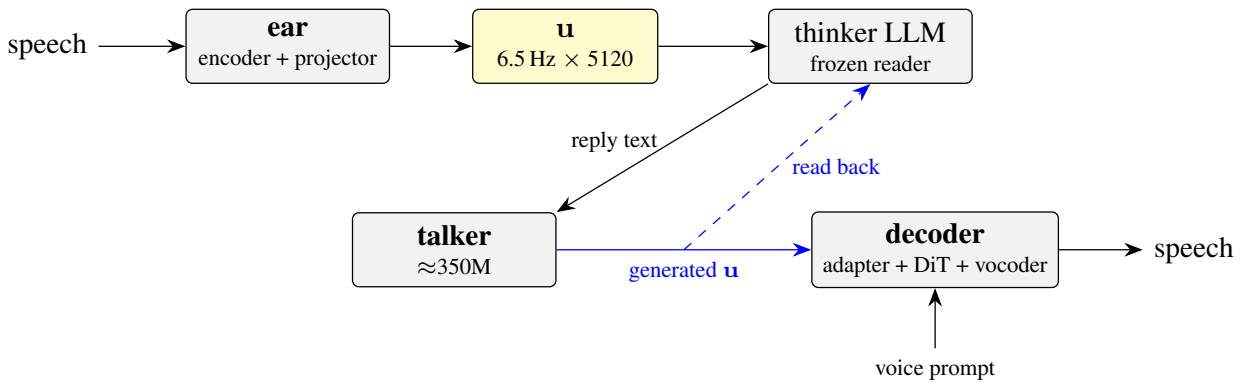

\section{Method}
\label{sec:method}
\paragraph{Writability.} Let $R$ be a candidate generation target with an encoder $\phi_R$ from speech to $R$ and a renderer $\rho_R$ from $R$ back to speech. Its \emph{reconstruction reference} on a test set of teacher replies $\{(y_i, x_i)\}$ (text, speech) is $c_R = \mathrm{CER}\big(\rho_R(\phi_R(x_i)),\, y_i\big)$, the content error of rendering the teacher's own speech after encoding it into $R$. It is a reference, not a strict bound: a generator can avoid the disfluencies and noise of the recording and occasionally beat it. A generator $g_R$ trained under a fixed budget (data, architecture, steps) to map $y$ to $R$ reaches $e_R = \mathrm{CER}\big(\rho_R(g_R(y_i)),\, y_i\big)$. We call $\Delta_R = e_R - c_R$, computed per language, the \emph{writability gap} of $R$. Subtracting $c_R$ removes differences in renderer quality between representations. Representations are usually chosen to minimise $c_R$; we find that $\Delta_R$ differs far more between representations than $c_R$ does (\cref{sec:exp-codec}), and therefore choose the target by $\Delta_R$. $\Delta_R$ measures spoken content only; we report voice similarity and prosody separately (\cref{sec:exp-recon}). The rest of this section describes the target we deploy, the audio-input embedding of a speech LLM, and the system built around it.

\subsection{The listener's space}
Let $E$ be a frozen speech encoder and $P$ the audio projector of a speech LLM with hidden size $D$. For a waveform $x$, the LLM consumes
\begin{equation}
\vlang = P(E(x)) = (\mathbf{u}_1,\dots,\mathbf{u}_T), \qquad \mathbf{u}_t \in \mathbb{R}^{D}.
\end{equation}
We use the encoder of Qwen3-ASR~\citep{qwen3asr2026}, which emits 13 frames per second of audio (1\,s blocks after three stride-2 convolutions), and the projector of a 32B speech LLM~\citep{duplexjev2026}, which stacks two encoder frames (1792 dims) and maps them through RMSNorm and a SwiGLU MLP to $D=5120$. Hence \vlang runs at \textbf{6.5 vectors per second}. We extract it over 30\,s blocks with the encoder's true output length; an earlier implementation that assumed 6.25\,Hz silently dropped the last $\approx$4\% of every block, which we found to cause clipped word endings and tremor in generated speech (\cref{app:freeze}). The projector is trained only so that the LLM understands speech; nothing in its objective asks it to be invertible or generative. For the output side we freeze one version of $(E,P)$, independent of later re-training of the listening model.

Linear and small-MLP probes on 11k utterances (ESD zh/en, Expresso) show what \vlang keeps. From one frame with one frame of context on each side it predicts log-F0 at 8 sub-frame points with correlation 0.80 (mel filterbank: 0.84), energy with 0.96, and the F0 shape \emph{within} a 154\,ms frame with 0.54 (mel: 0.54); from utterance-pooled \vlang, a linear classifier recognizes emotion of unseen speakers with 94.6\% accuracy (4 classes; mel: 50.4\%). \vlang is not speaker-free: a linear projection trained on 18 speakers verifies 6 held-out speakers with 8.4\% EER (mel: 12.7\%; continuous latents of the Qwen3-TTS 12.5\,Hz codec: 10.0\%, its semantic first codebook alone: 19.2\%), and it carries far more emotion than the codec latents (94.6\% vs.\ 67.8\%). We therefore do not rely on \vlang lacking timbre; the \dec is conditioned on a voice prompt that dominates timbre (\cref{sec:exp-recon}).

\subsection{Rendering \vlang to audio}
The \dec turns \vlang into a 24\,kHz waveform in three streaming stages. (i) An \emph{adapter} (causal conv + 20 Transformer blocks with banded attention, 2-vector look-ahead) upsamples each $\mathbf{u}_t$ into four slots and predicts, per slot, a distribution over the 6,561 speech tokens of CosyVoice~3~\citep{du2025cosyvoice3} plus a small continuous residual; slots run at 26/s and the duplicated slot at each 1\,s block boundary is dropped to recover 25 tokens/s. (ii) The adapter output conditions CosyVoice~3's chunk-causal flow-matching DiT and token embeddings, taken from the released weights and never fine-tuned on our data (only step-distilled, below), which produce mel frames given a voice prompt; the prompt is itself passed through the ear and the adapter, so prompt and target share one interface. (iii) A causal HiFT vocoder converts mel to waveform; we keep its sinusoidal source phase continuous across streaming windows (\emph{absolute-phase} continuation), which removes chunk-boundary clicks.

\paragraph{Training.} Only the adapter is trained, self-supervised: speech $\to$ \vlang $\to$ CosyVoice~3 tokens of the same speech, i.e.\ the CosyVoice tokenizer serves as a scaffold and no transcript is needed. We found that fine-tuning the DiT on our (few-speaker) data steadily eroded its zero-shot voice cloning (similarity to unseen speakers 0.58 $\to$ 0.46 $\to$ 0.38 over successive fine-tunes), so the \dec keeps the original DiT weights. Finally, the 20-step DiT with guidance is distilled into a 4-step guidance-free student (3k steps, multi-speaker prompt pool); deployment uses two steps. On unseen speakers, driving the same DiT with \vlang instead of the true CosyVoice tokens costs little in content and some timbre: with the four steps the student was distilled for, speaker similarity is 0.517 vs.\ 0.580 and CER 11.4/9.7\% vs.\ 12.9/8.9\% (zh/en); at the two steps we run in deployment for latency, similarity drops to 0.465 while CER stays at 12.8/9.5\% (details in \cref{sec:exp-recon}). On long replies the step count barely matters for content (CER 1.51\% at four steps vs.\ 1.59\% at two). Timbre therefore comes from the voice prompt, not from \vlang. The adapter is trained on the speech of the \talker corpus (read, conversational, expressive and teacher speech) and then continued with voice perturbation on multi-speaker Emilia data (about 6k speakers), so that \vlang-to-token mapping does not depend on a few voices; the distillation uses the same multi-speaker prompt pool.

\subsection{Writing \vlang: the \talker}
The \talker is an encoder--decoder Transformer with $d=1024$ and 16 heads: a 4-layer text encoder and a 12-layer autoregressive decoder over \vlang frames ($\approx$350M trainable parameters, plus a frozen 2560-dim token-embedding table and tokenizer taken from a 4B speech LLM).

\paragraph{Inputs.} The thinker streams its reply text; the \talker never sees thinker hidden states, so the thinker can be swapped without retraining. Each text token is embedded, tagged with a language embedding (zh/en/ja), and encoded into a text memory. Sound events are attached at the word level as a 12-dim vector: nine point events (e.g.\ laugh, cough, sigh, breath), two span events (laughing-while-speaking, stress), and an ``annotated'' flag; point events that occupy their own time are carried by a placeholder token. An optional utterance-level condition (15-dim: 10 emotions, laughter, breathiness, three speaking-style scores) is added to every frame. The previous turn, given either as its \vlang (last $\approx$25\,s) or as text, passes through a separate 2-layer encoder and is prepended to the memory; it is always visible.

\paragraph{Reading cursor.} Instead of attending to the whole reply, each decoder step attends to the context and to text tokens up to $c_t+3$, where $c_t$ is a reading cursor. A small head predicts how many tokens to advance (0--3) and $c_t$ accumulates the expected advance. This makes attention monotone, lets the \talker start after the first few tokens arrive, and lets it pause on a token (for an event or a lengthened syllable) without a separate duration model. At inference a guard forces the cursor forward if it stalls for 20 frames ($\approx$3\,s); generation stops when the cursor reaches the end-of-reply token and a stop head fires, or two frames later.

\paragraph{Output head.} Frames are predicted in a whitened space ($z=(\vlang-\mu)U/s$, PCA basis $U$ fit on real \vlang). A regression head predicts all 5120 dimensions; a flow-matching head~\citep{lipman2023flow} (4 adaLN-MLP blocks, width 768, conditioned on the decoder state) generates the leading 1024 whitened dimensions, which replace the regressed ones. We sample with 8 Euler steps at temperature 0. Pure regression produces over-smoothed frames whose mean lies off the data manifold~\citep{meng2024melle}; the flow head restores frame-level detail.

\subsection{Training}
All targets are \vlang extracted from audio by the frozen ear, so any speech with a transcript can supervise the \talker. \emph{Stage~1 (content).} We pre-train on a mixture of teacher speech and real speech: replies, read text, dialogues, and long-form answers spoken by the Qwen3-Omni talker~\citep{qwen3omni2025} (teacher), conversational and read corpora in Chinese, English and Japanese, and synthetic number/polyphone sentences; then fine-tune on a high-quality teacher subset with $\approx$26\% protection data. \emph{Stage~2 (expression).} We add the event and utterance conditions (new layers zero-initialized, 30\% condition dropout) and train on labelled expressive speech: tag-conditioned TTS outputs, a small set of commercial TTS recordings with explicit event and stress marks, real conversational speech annotated for breath, laughter and lengthening, and emotional corpora. Utterance conditions are produced by the 32B ear. Point events are up-sampled and their gap frames up-weighted in the regression, flow and cursor losses. Losses are a regression loss on whitened frames, the flow-matching loss on the leading dimensions, cross-entropy on cursor advances, and a stop loss.
Stage~1 trains from scratch on 334k training items: 299k source utterances (about 670 hours of unique audio, 39\% of it teacher speech, \cref{app:hours}) plus 35k same-speaker concatenations of them, 1{,}148 hours when counted per item (AdamW, lr $3\times10^{-4}$, 40k steps, length-bucketed batches), then fine-tunes for 5k steps on a 148k-utterance teacher-heavy subset (lr $5\times10^{-5}$). Stage~2 continues from this checkpoint for eight rounds of 6k--15k steps on 290k--490k utterances with conditions (\cref{app:stage2}). The full Stage-2 lineage is listed in \cref{tab:stage2}.

\subsection{Reading generated \vlang}
Because \vlang is the LLM's own input format, the frozen LLM can consume generated frames exactly as it consumes heard speech, with no vocoder or re-encoding in between. We use this in two ways: as an evaluation probe (transcribe, judge emotion, stress and events from generated \vlang) and to compare reading generated frames with reading the audio rendered from them (\cref{sec:exp-loop}). Agreement between the two indicates that the \talker writes inside the region the listener understands, rather than producing frames that only the \dec can decode.

\subsection{Deployment}
The thinker (32B, FP8) and the \talker share one GPU under CUDA MPS. The \talker runs one CUDA-graph replay per frame for all sessions, with preallocated KV caches, so sessions join and leave at any step; it starts once six text tokens have arrived and re-encodes the (bidirectional) text memory as more text streams in, which only affects tokens not yet read. The \dec batches DiT chunks across sessions with cached prefixes.

\section{Experiments}
\label{sec:exp}
\subsection{Setup}
\paragraph{Systems.} Our deployed system pairs a 32B thinker with the 350M \talker and the \dec (\cref{sec:method}). For scale we compare \talker{}s of 4B (initialised from a 4B speech LLM) and 32B (sharing the thinker's weights with LoRA), trained on the same targets. As alternatives for the speaking side we use two released variants of the same system that keep the thinker but replace \vlang: a codec \talker (fine-tuned Qwen3-TTS~\citep{qwen3tts2026}) and a tag-conditioned CosyVoice~3 cascade~\citep{du2025cosyvoice3}. The teacher for content is Qwen3-Omni's talker~\citep{qwen3omni2025}.
\paragraph{Test sets.} \emph{Long replies}: 150 assistant replies (50 each zh/en/ja, 45--150\,s of speech, mean 98\,s). \emph{Polyphones}: 298 Chinese sentences with 662 polyphonic occurrences. \emph{Reconstruction}: 80 utterances from 80 unseen speakers (CN-Celeb / VoxCeleb test) and 124 from seen speakers, each with a prompt from another utterance of the same speaker. \emph{Expression}: NVV-SuperBench (en, zh) and 200 held-out stress sentences (100 en, 100 zh). All sets and model files are frozen with checksums (\cref{app:freeze}).
\paragraph{Metrics and judges.} Content is scored by Qwen3-ASR~\citep{qwen3asr2026} (CER for zh, kana-level CER for ja, WER for en); long replies are split at pauses into 12--25\,s segments before transcription. Speaker similarity uses CAM++~\citep{wang2023campp}. Polyphones are judged by forced alignment against both candidate readings. Expression uses external judges (Gemini for NVV, WhiStress for English stress) next to the 32B ear reading \vlang.
Emotion is judged by emotion2vec+ large~\citep{ma2024emotion2vec}. Independent recognisers and a listening test are reported in \cref{app:indep,app:quality}.

\subsection{Is \vlang renderable?}
\label{sec:exp-recon}
We take real speech, extract \vlang with the frozen ear, and render it back with the \dec, prompting with a different utterance of the same speaker. \Cref{tab:recon} reports speaker similarity to the reference speaker (CAM++ cosine) and transcription error, on 80 utterances from speakers never seen in training (CN-Celeb / VoxCeleb test speakers) and 124 utterances from seen speakers. As a reference point we drive the same CosyVoice~3 DiT with the true CosyVoice tokens of the utterance, which is what the TTS model itself was built for. Content survives the round trip: CER with \vlang is on par with the true tokens. Timbre is supplied by the prompt even though \vlang itself encodes speaker identity (\cref{sec:method}): when the same \vlang is rendered with the voice prompt of a different unseen speaker of the same language, the output is closer to the prompt speaker than to the original speaker in 98.8\% of the 80 utterances. With the four steps the \dec was distilled for, similarity on unseen speakers is 0.517 against 0.580 for true tokens, and it drops to 0.465 at the two steps used in deployment. The noisy in-the-wild recordings of the unseen set explain the high absolute CER of all rows. Prosody survives only in part. After DTW alignment to the original, the F0 contour of speech rendered from \vlang correlates at 0.69 (4 steps; 0.68 at 2 steps) with the original, against 0.77 for true tokens, 0.96 for re-vocoding the original mel, and 0.14 for another utterance of the same speaker.

\begin{table}[t]
\centering
\small
\caption{Round trip speech $\to$ \vlang $\to$ speech. SIM: speaker similarity to the reference speaker (higher is better); CER/WER in \% on zh/en (lower is better). All rows use the original CosyVoice~3 DiT weights.}
\label{tab:recon}
\resizebox{\columnwidth}{!}{\begin{tabular}{lcccccc}
\toprule
 & \multicolumn{3}{c}{Unseen speakers} & \multicolumn{3}{c}{Seen speakers} \\
Conditioning & SIM & zh & en & SIM & zh & en \\
\midrule
True CosyVoice tokens (10 steps) & 0.580 & 12.9 & 8.9 & -- & -- & -- \\
\vlang, 10 steps (teacher) & 0.529 & 11.6 & 9.9 & -- & -- & -- \\
\vlang, 4 steps (distilled) & 0.517 & 11.4 & 9.7 & 0.581 & 7.7 & 3.4 \\
\vlang, 2 steps (deployed) & 0.465 & 12.8 & 9.5 & 0.543 & 8.0 & 3.4 \\
\midrule
Same speaker, another utterance & 0.591 & -- & -- & -- & -- & -- \\
\bottomrule
\end{tabular}}
\end{table}

\subsection{Which targets are writable?}
\label{sec:exp-codec}
\paragraph{Protocol.} We train the first-stage \talker (\cref{sec:method}) on each target while keeping everything else fixed: the text encoder, the 12-layer decoder, the reading cursor, the 334k training items (\cref{sec:method}), the optimiser and 40k steps, with batch sizes scaled so that every model sees the same audio hours (25.6k\,h). We match data, steps and audio exposure, not FLOPs; the codec \talker, with 25\% more parameters and 1.9$\times$ longer sequences, receives more compute than ours. Continuous targets are written with a per-frame regression head (\vlang also with its default flow-matching head); discrete targets with a softmax head. The targets are: (a) \vlang, the projector output of our speech LLM; (b) $E$, the audio encoder output before the projector (1792 dims; the encoder is the frozen Qwen3-ASR encoder~\citep{qwen3asr2026}); (c) CosyVoice3 S3 semantic tokens~\citep{du2025cosyvoice3}, at their native 25\,Hz and grouped four per frame to 6.25\,Hz; (d) Qwen3-TTS 12.5\,Hz codec tokens (16 codebooks of 2048; the first by the decoder, the rest by a depth transformer as in Qwen3-TTS~\citep{qwen3tts2026}), and (d$'$) the continuous latent that the same codec's decoder computes from these tokens (512 dims at 12.5\,Hz, also stacked in pairs to 6.25\,Hz), regressed and fed to the same decoder, so that its reference is the codec's (\cref{app:cq}); three external encoders averaged to 6.25\,Hz: (e) Whisper-large-v3~\citep{radford2023whisper}, (f) the Qwen2-Audio-7B encoder~\citep{chu2024qwen2audio} and (g) the Kimi-Audio encoder~\citep{kimiaudio2025}, the latter two initialised from Whisper-large-v3 and then trained inside an audio LLM; and (h) a controlled pair: we fine-tune Whisper-large-v3 on 2.4k\,h of our transcribed zh/en/ja training speech (40k steps, matched encoder optimiser), read either by its own decoder (ASR fine-tuning) or by Qwen3-1.7B through a two-layer projector with LoRA (LLM fine-tuning); only the reader differs. $E$, \vlang and S3 tokens are rendered by the same \dec (2 steps); Whisper, Qwen2-Audio and Kimi-Audio features are first mapped to S3 tokens by a small adapter and then rendered the same way; codec tokens use the codec's own decoder, and because they carry timbre the codec \talker is additionally conditioned on the Qwen3-TTS speaker embedding of the same reference voice. Each target's \emph{reconstruction reference} re-encodes the teacher's speech into the target and renders it back through the same path, giving a per-representation reference for what rendering delivers (not a strict bound). The writability gap is the \talker's CER minus its own reference, computed per language and averaged over Chinese and English (Japanese is excluded: pooling languages lets a target that beats its reference in one language hide its gap in another, and the Qwen2-Audio encoder's Japanese reference is 15.4\%).

\begin{table}[t]
\centering
\small
\caption{Writability ladder (150 long replies, CER/\%). Ref.: teacher speech re-encoded into the target and rendered back. Gap: \talker minus reference, per language, averaged over zh and en. Two seeds unless marked $^\dagger$ (one seed); values are seed means, ranges in brackets.}
\label{tab:ladder}
\resizebox{\columnwidth}{!}{\begin{tabular}{lcccc}
\toprule
Target & Ref. & Talker & Talker & Gap \\
 & zh+en & All & zh+en & zh+en \\
\midrule
$E$ (encoder, before projector) & 0.99 & 2.17 & 1.76 & \textbf{+0.77} [0.73, 0.80] \\
\vlang (after projector), regression & 0.99 & 2.46 & 1.43 & \textbf{+0.44} [0.30, 0.59] \\
\vlang, flow matching + regression & 0.99 & 2.81 & 1.74 & +0.75 [0.54, 0.95] \\
Qwen2-Audio encoder & 1.32 & 5.76$^\ast$ & 1.70 & \textbf{+0.38} [0.38, 0.39] \\
Kimi-Audio encoder & 0.86 & 2.79 & 1.61 & +0.75 [0.64, 0.87] \\
\midrule
S3 tokens, 4 per frame (6.25\,Hz) & 0.87 & 3.71 & 2.79 & +1.92 [1.85, 1.99] \\
Whisper-large-v3 encoder & 0.84 & 3.81 & 3.06 & +2.22 [2.12, 2.32] \\
Codec (Qwen3-TTS 12.5\,Hz) & 0.79 & 4.54 & 3.64 & +2.85 [2.75, 2.96] \\
S3 tokens, 25\,Hz$^\dagger$ & 0.87 & 6.92 & 7.19 & +6.32 \\
\midrule
(d$'$) Codec latent, continuous, 12.5\,Hz & 0.79 & 2.28 & 1.75 & +0.96 [0.94, 0.98] \\
(d$'$) Codec latent, continuous, 6.25\,Hz & 0.79 & 2.59 & 1.89 & +1.10 [1.05, 1.15] \\
\midrule
(h) Whisper + ASR fine-tuning$^\ddagger$ & 0.90 & 2.54 & 1.92 & +1.03 [0.66, 1.26] \\
(h) Whisper + LLM fine-tuning$^\ddagger$ & 0.87 & 2.44 & 1.53 & +0.66 [0.51, 0.84] \\
\bottomrule
\end{tabular}}
\\[2pt]{\footnotesize $^\ast$Dominated by Japanese, where the Qwen2-Audio reference itself is 15.4\%. $^\ddagger$Two encoder fine-tuning runs $\times$ two \talker seeds; range over the four.}
\end{table}

\paragraph{The ladder.} \Cref{tab:ladder} separates into two groups. The understanding spaces ($E$, \vlang, Qwen2-Audio, Kimi-Audio) stay within 0.4--0.8 points of their references; semantic tokens, Whisper features and codec tokens stay 1.9--2.9 points above theirs, although their references are as good or better (0.79--0.87 vs.\ 0.99). The groups do not overlap across seeds (worst understanding-space run +0.95, best token run +1.85). The codec's continuous latent lands next to the first group with Qwen3-ASR (+0.96 and +1.10); with the independent recognisers it is at +2.1 and +3.2, far below its own tokens (+5.4) but above the encoder spaces (\cref{app:cq}). Re-scoring all systems with recognisers unrelated to our targets (Paraformer for Chinese, Whisper for English) keeps the groups apart (+0.9--1.3 vs.\ +2.8--5.4) but not the order inside the understanding group (\cref{app:indep}). On short read sentences from a public test set (FLEURS, \cref{app:fleurs}), S3 and codec tokens remain far behind (1.5--2 times the error of the encoder spaces), but Whisper features are only slightly worse than the audio-LLM encoders: the Whisper contrast below is a property of long replies. Naturalness does not follow the ladder: 23 raters place targets rendered by the same \dec within 0.20 MOS of each other and the codec path 1.4 points lower (\cref{app:quality}).

\paragraph{Explanations that do not account for the gap.} \emph{Reconstruction}: the codec is the best reconstructor and the worst target. \emph{Frame rate}: S3 tokens at 25\,Hz collapse into repetitions (+6.3); grouping them to 6.25\,Hz, close to the 6.5\,Hz of \vlang, removes most repetitions but leaves a +1.9 gap. \emph{Convergence within the budget} (seed-1 runs, all languages): the \vlang \talker's CER is 35--40\% below the codec \talker's at every checkpoint (10k--40k steps; 2.77 vs.\ 4.52\% at 40k), with both curves flattening. Tripling the budget (120k steps, one seed; \cref{app:budget}) does not close the gap: \vlang ends at +0.63 and S3 tokens at +2.36, neither better than under the original budget, and the codec \talker diverges after about 32k steps in two attempts. \emph{Output head}: regression alone is at least as good as flow matching (+0.44 vs.\ +0.75; \cref{app:quality}). \emph{LLM input layer}: $E$ before the projector is as writable as \vlang after it (+0.77 vs.\ +0.44--0.75). \emph{Acoustic content}: with the codec's information and decoder held fixed, regressing its continuous latent instead of predicting its tokens lowers the gap from +2.85 to +0.96, with one of the lowest Japanese errors (3.3\%), whereas a lower sampling temperature for the tokens does not help; discreteness accounts for two thirds of the codec's gap (40--60\% with the independent recognisers), but the encoder spaces keep an advantage over the latent under the independent recognisers. The regressed latent scores lower than the sampled tokens on UTMOS (2.51 vs.\ 2.87; \cref{app:cq}).

\paragraph{A continuous exception: Whisper.} Continuity is not sufficient. Off-the-shelf Whisper-large-v3 is a strong speech-understanding encoder, yet its features are as hard to write as semantic tokens (+2.22). The Qwen2-Audio encoder has the same architecture and starts from the same Whisper weights, but is then trained inside an audio LLM; its features are as writable as ours (+0.38). The Kimi-Audio encoder~\citep{kimiaudio2025}, from a different developer, also starts from Whisper-large-v3 and is fine-tuned jointly with its LLM; with a reference as good as Whisper's (0.86 vs.\ 0.84), it is written 1.5 points closer to it (+0.75 vs.\ +2.22). Each pair also differs in data and tasks, so we test the LLM reader directly (rows (h)): with matched weights, data and steps, we fine-tune Whisper with its own decoder or an LLM as reader, twice each (\cref{app:ctl}). In-domain transcription training roughly halves Whisper's gap with either reader (+1.03 and +0.66). The LLM arm is lower by 0.68 in the first run (+0.51 vs.\ +1.19) but by 0.07 in the second (+0.80 vs.\ +0.87), while each arm moves by 0.3 between runs. An effect of the reader beyond in-domain training is therefore not established.

\subsection{How small can the \talker be?}
\label{sec:exp-scale}
\Cref{tab:scale} compares \talker{}s of three sizes on the 150 long replies, all rendered by the same deployed \dec (two steps) and transcribed by Qwen3-ASR; Japanese is scored on kana. The 350M \talker is slightly better overall than a 4B \talker initialised from a speech LLM, and about one point behind a 32B \talker. Errors do not grow along the reply: CER per quarter of the reply stays flat (2.4/3.0/2.3/2.8\% for 350M), and no reply collapses.

\begin{table}[t]
\centering
\small
\caption{Long-reply content accuracy (CER/WER \%, lower is better) by \talker size; same \dec (2 steps) for all. ``Coll.'': replies with a quarter above 30\% error. ``Dur.'': duration relative to the teacher.}
\label{tab:scale}
\resizebox{\columnwidth}{!}{\begin{tabular}{lcccccc}
\toprule
\talker & All & zh & en & ja & Coll. & Dur. \\
\midrule
350M (ours, deployed) & 2.61 & 1.55 & 1.94 & 4.34 & 0.0 & 0.97 \\
4B & 2.82 & 1.21 & 1.46 & 5.79 & 0.0 & 1.13 \\
32B & 1.59 & 0.95 & 0.97 & 2.85 & 0.2 & 1.04 \\
\midrule
Teacher speech (Qwen3-Omni) & 1.87 & -- & -- & -- & -- & 1.00 \\
\bottomrule
\end{tabular}}
\end{table}

The 4B and 32B \vlang were generated offline by research scripts and the 350M \vlang by the streaming release engine. Polyphone accuracy and its decomposition (\dec vs.\ expressive training) are reported in \cref{tab:poly} in the appendix; the codec \talker of \cref{sec:exp-codec} also reads polyphones worse (minority readings 80.7\% vs.\ 90.1\%).

\subsection{Paralinguistic expression}
\label{sec:exp-para}
The thinker marks sound events (laugh, cough, sigh, breath) and stressed words in its reply text; the \talker has to perform them in \vlang without reading the marks aloud. We judge the rendered audio with external models wherever one exists, and report the 32B ear (which reads generated \vlang directly) alongside.

\begin{table}[t]
\centering
\small
\caption{Paralinguistic control. NVV: Gemini judge, paired F1. Stress: fraction of sentences whose target word is judged stressed, with / without the stress mark in the text.}
\label{tab:para}
\resizebox{\columnwidth}{!}{\begin{tabular}{lcccc}
\toprule
 & \multicolumn{2}{c}{NVV F1} & \multicolumn{2}{c}{Stress (en)} \\
System & en & zh & WhiStress & 32B ear \\
\midrule
Ours (350M \talker, \vlang) & 0.75 & 0.85 & 0.91 / 0.55 & 0.96 / 0.59 \\
Previous release (32B \talker, \vlang) & 0.60 & 0.77 & -- & -- \\
Codec variant (Qwen3-TTS) & 0.63 & 0.77 & -- & -- \\
Tag cascade (CosyVoice~3) & 0.80 & 0.86 & -- & -- \\
\midrule
Teacher recordings & -- & -- & 1.00 & -- \\
\bottomrule
\end{tabular}}
\end{table}

\paragraph{Non-verbal events.} On NVV-SuperBench (Gemini-based judge, paired F1 over the four event types) the deployed system is above a codec-based variant of our own system and the previous 32B-\talker release, and below a tag-conditioned CosyVoice~3 cascade whose token language model was fine-tuned on such tags.

\paragraph{Stress.} On 100 held-out English sentences whose reply marks one contrastive word, we render the \talker's \vlang and ask WhiStress~\citep{yosha2025whistress} which words are stressed. With the mark, the target word is detected as stressed in 91\% of sentences; without the mark, 55\%, i.e.\ the \talker partly infers contrastive stress from the text alone. The 32B ear reading \vlang directly gives 96\% and 59\%, so the external judge and the listener agree.

\paragraph{Emotion.} We judge four emotions (neutral, happy, sad, angry) with emotion2vec+ large~\citep{ma2024emotion2vec}, restricted to these four classes (chance 25\%). \emph{Rendering:} 440 ESD test utterances (zh 240 / en 200, balanced) are encoded to \vlang and rendered by the \dec with a neutral read-speech prompt, so that emotion cannot leak from the prompt. Accuracy drops from 95.7\% on the originals to 74.8\% at two steps (72.3\% at four); the 32B ear reading the same \vlang directly scores 90.2\%. \emph{Control:} the \talker was trained with an utterance-level emotion condition (labels from the 32B ear on about a fifth of the Stage-2 data, mostly neutral), but setting it does not move the judged emotion: on 200 sentences, target hits are 76\% / 18\% / 11\% / 2\% (neutral / happy / sad / angry) against 68\% / 22\% / 9\% / 2\% with no condition. We report this as a negative result (\cref{sec:limits}).

\subsection{Reading generated \vlang}
\label{sec:exp-loop}
Because \vlang is the speech LLM's own input space, the frozen LLM can read what the \talker writes without any audio in between. We ask the frozen 32B model (the same checkpoint whose encoder defines \vlang, no further training) to transcribe three inputs for the 150 long replies: \vlang encoded from the teacher's speech (\emph{real}), \vlang generated by the 350M \talker after SFT and fed back directly (\emph{gen}), and the same generated \vlang rendered by the \dec (2 steps) and re-encoded (\emph{re-enc}).

\begin{table}[t]
\centering
\small
\caption{Closed loop: the frozen 32B LLM transcribes \vlang (150 long replies, CER/\%, Japanese in kana). No transcript exceeds 30\% CER in any condition.}
\label{tab:loop}
\resizebox{\columnwidth}{!}{\begin{tabular}{lcccc}
\toprule
Input to the LLM & All & zh & en & ja \\
\midrule
Teacher speech $\to$ \vlang (\emph{real}) & 2.42 & 1.04 & 0.66 & 5.55 \\
Generated \vlang, read directly (\emph{gen}) & 2.18 & 1.04 & 1.60 & 3.90 \\
Generated \vlang $\to$ audio $\to$ \vlang (\emph{re-enc}) & 2.84 & 1.58 & 1.38 & 5.56 \\
\bottomrule
\end{tabular}}
\end{table}

\Cref{tab:loop} shows that the LLM reads generated \vlang as accurately as \vlang from real recordings (2.18 vs 2.42), and more accurately than after a round trip through audio (2.84). A dialogue system can therefore keep its own previous turns in context as \vlang, and use the same frozen model as a judge of what it said, without re-encoding audio. The loop also localises where paralinguistic detail is lost. On the 200 held-out stress sentences of \cref{sec:exp-para}, the frozen 32B LLM, asked which word (if any) is specially stressed, picks the target word in 0.905 of tag-conditioned generations when it reads the generated \vlang directly, and in 0.994 of the English teacher recordings. After rendering with the \dec and re-encoding, the same judge finds the target in only 0.551 (0.713 / 0.389) and otherwise answers that no word is stressed (0.414), although the external WhiStress judge still places the strongest stress on the target in 0.91 of the English renderings. The \talker thus writes stress the ear recognises; the \dec keeps the relative prominence but flattens it, consistent with the prosody loss measured in \cref{tab:recon}. The flattening is largely a cost of our 2-step deployment setting: rendering the same \vlang with the four steps the \dec was distilled for raises the re-encoded target rate from 0.551 to 0.774 while WhiStress is unchanged (0.91), so the extra step recovers absolute prominence rather than which word is stressed.

\subsection{Ablations}
\label{sec:exp-abl}
The \talker can condition on the previous turn's \vlang. On 200 held-out conversational replies (NCSSD, 100 zh / 100 en), context shortens the reply towards the human's duration (ratio 1.13 without context, 1.05 with the true or a shuffled previous turn), but true context is not closer to the human reply than shuffled context in F0 or energy contour (F0 correlation 0.31 vs.\ 0.30; energy 0.58 vs.\ 0.59) or in CER (5.04 vs.\ 5.22): the context path acts as a register cue, not as turn-specific prosodic planning.

\subsection{System}
\label{sec:exp-system}
On a single H100 the released system (32B thinker, 45.0\,GB; 350M \talker with the \dec, 25.5\,GB) delivers the first audio packet 0.23--0.26\,s after the end of the user turn for one stream, measured at the client. With 8, 16, 24 and 32 sessions arriving within 10\,s, the median / P90 first-packet latency is 0.44/0.77, 0.44/0.56, 0.58/0.94 and 0.67/0.80\,s.

\section{Limitations}
\label{sec:limits}
\paragraph{Scope of the writability evidence.} The ladder (\cref{tab:ladder}) uses one \talker size (350M), one training budget and one content metric (CER) in two languages; writability under larger \talker{}s is untested and the longer budget was run with one seed (\cref{app:budget}), the codec path uses its own decoder, the codec's continuous latent was run with one codec and no listening test, continuous targets are regressed while tokens are sampled (we compare target--head pairs), and independent recognisers preserve the two groups but not the order within them. On short public test sentences only the token targets stay clearly behind; the gap between Whisper and the other encoders largely disappears (\cref{app:fleurs}). The Whisper vs.\ Qwen2-Audio and Kimi-Audio contrasts also differ in data and tasks. The controlled fine-tune uses one LLM (1.7B, LoRA), 2.4k\,h from the \talker's own training distribution (a quarter shared with its training items) and two runs per reader; it does not resolve an effect of the reader, so why some encoder spaces are more writable than off-the-shelf Whisper remains open beyond in-domain training.

\paragraph{System claims.} Paralinguistic control and latency are demonstrations without a matched baseline. Several paralinguistic judges share the LLM that defines \vlang; the listening test is small (23 raters, six replies). The emotion condition was not learned, and true dialogue context does not beat shuffled context (\cref{sec:exp-para,sec:exp-abl}). The deployed two-step \dec costs naturalness, unseen-voice similarity and rendered stress relative to four steps (\cref{app:quality,tab:recon,sec:exp-loop}).

\section{Conclusion}
Speech generation targets should be chosen for writability as well as reconstruction: under matched budgets, speech-LLM encoder spaces are written to within 0.4--0.8 CER points of their reference, vs.\ 1.9--2.9 for semantic and codec tokens; a codec's continuous latent is far easier to write than its tokens, and off-the-shelf Whisper is hard until fine-tuned in-domain. We recommend reporting it next to reconstruction.

\section*{Impact Statement}
This work makes spoken dialogue systems faster and more expressive. The same properties raise risks. The decoder clones a voice from a short prompt (\cref{sec:exp-recon}), which can be misused for impersonation or fraud; deployments should require consent for cloned voices, and our released weights carry a non-commercial research licence. Expressive synthetic speech is also harder to tell from human speech, so deployments should disclose that the user is talking to a machine; we did not add a watermark, and audio watermarking of \dec output is a natural extension. On data, the \talker is distilled from the speech of an existing open model (Qwen3-Omni) and trained on public corpora under their licences, plus a small set of commercial TTS recordings used under that provider's terms. Our judges include LLM-based models that may carry their own biases across languages and speakers, which is one reason we report external judges, independent recognisers and a listening test.

\section*{AI Disclosure Statement}
Generative AI was used substantively in this work. An LLM-based assistant, directed by the authors, wrote and ran much of the experiment and evaluation code, monitored training runs, analysed results, and drafted and edited the text; the authors designed the study, decided which experiments to run, checked the results and take responsibility for all content. Generative models are also part of the method and evaluation, as described in the paper: the \talker is distilled from speech produced by an existing speech model, and several judges are LLM-based.

\bibliography{refs}
\bibliographystyle{icml2027}

\newpage
\appendix
\onecolumn
\section{Version freeze and reproducibility}
\label{app:freeze}
All numbers in this paper are produced from the artifacts in \cref{tab:freeze}, frozen before the final evaluation runs; a manifest with full SHA-256 digests of 38 files is released with the code. Any artifact change requires re-running every affected number.

\begin{table}[h]
\centering
\small
\caption{Frozen artifacts (first 16 hex digits of SHA-256).}
\label{tab:freeze}
\begin{tabular}{lll}
\toprule
Component & Artifact & SHA-256 \\
\midrule
\vlang definition & extraction script (6.5\,Hz, 30\,s blocks, no truncation) & \texttt{789833c8c6d61ea0} \\
 & 32B speech LLM v1.4 shard list (encoder + projector) & \texttt{6dee7e936355963c} \\
\talker (350M) & training checkpoint & \texttt{b989a6f78ec4f5ce} \\
 & released weights & \texttt{2c852d43e7fdf216} \\
\dec & released weights (distilled to 4 steps) & \texttt{f7cea4a8843b2c80} \\
 & vocoder & \texttt{53d028ecf0f6b46d} \\
Thinker & 32B speech LLM v1.5 shard list & \texttt{ab06613e8f708f80} \\
Test sets & evalL (150 long replies) & \texttt{54f144a1f0eec423} \\
 & read265 (polyphones) & \texttt{9427f50f01a01784} \\
 & NVV-SuperBench (en / zh) & \texttt{aff88726cdb4a826} / \texttt{08e9a8ea41667f77} \\
\bottomrule
\end{tabular}
\end{table}

\section{Stage-2 training rounds}
\label{app:stage2}
Stage~2 is a chain of short fine-tuning rounds, each initialised from the previous one (\cref{tab:stage2}). Rounds differ in which conditions are introduced (paralinguistic tags, word-level events, dialogue context, stress) and in data mixture; side branches that were not continued are omitted. Utterance counts include on-the-fly augmented copies (event-token and dropped-tag variants, same-speaker concatenations).

\begin{table}[h]
\centering
\small
\caption{Lineage of the deployed \talker. Steps at the checkpoint that was continued.}
\label{tab:stage2}
\begin{tabular}{lrrl}
\toprule
Round & Steps & Utterances & Initialised from \\
\midrule
Stage 1 (content) & 40,000 & 334,356 & scratch \\
SFT on teacher speech & 5,000 & 147,945 & Stage 1 \\
Expressive 1 (tags, events, context) & 15,000 & 293,071 & SFT \\
Expressive 2 (event up-weighting) & 10,000 & 407,236 & Expr.\ 1 \\
Expressive 3 & 10,000 & 407,236 & Expr.\ 2 \\
Expressive 4 & 6,000 & 467,128 & Expr.\ 3 \\
Expressive 5 & 8,000 & 470,440 & Expr.\ 4 \\
Expressive 6 & 10,000 & 438,105 & Expr.\ 5 \\
Expressive 7 & 6,000 & 470,428 & Expr.\ 6 \\
Deployed (stress) & 6,000 & 486,604 & Expr.\ 7 \\
\bottomrule
\end{tabular}
\end{table}

\section{Training data by source}
\label{app:hours}
\Cref{tab:hours} lists the audio used by Stage~1 and by the SFT round, after the training length filter (0.6--60\,s; the alignment-coverage filter removes a further few percent, and same-speaker concatenation adds 35k composite utterances). The codec \talker of \cref{sec:exp-codec} uses exactly the same utterances.

\begin{table*}[t]
\centering
\small
\caption{Training audio by source group (hours / utterances, before the coverage filter).}
\label{tab:hours}
\begin{tabular}{lrr}
\toprule
Source group & Stage 1 & SFT \\
\midrule
Teacher speech (Qwen3-Omni talker: read, chat, dialogue, long, tagged) & 264.0\,h / 97.9k & 263.9\,h / 97.9k \\
Public read and spontaneous speech (Emilia zh/en/ja, AISHELL-1, Common Voice ja) & 280.5\,h / 109.0k & 80.2\,h / 20.0k \\
Conversational corpora (MagicData-RAMC, NCSSD zh/en) & 43.5\,h / 39.0k & -- \\
Expressive corpora (ESD, EmotionTalk, Expresso, MagicData paraling., NVSpeech) & 30.0\,h / 23.0k & 9.6\,h / 8.0k \\
Synthetic TTS (polyphones, numbers, tagged replies) & 51.7\,h / 37.0k & 11.0\,h / 9.0k \\
\midrule
Total & 669.5\,h / 305.9k & 364.6\,h / 134.9k \\
\bottomrule
\end{tabular}
\end{table*}

\section{Polyphone accuracy and where it was lost}
\label{app:polyphone}
\Cref{tab:poly} reports pronunciation accuracy on 298 Chinese sentences that contain polyphonic characters (460 occurrences with the common reading, 202 with a minority reading), decided by forced alignment of the generated audio with both candidate readings. We separate the effect of the \dec and of expressive training on the \talker.

\begin{table}[h]
\centering
\small
\caption{Polyphone reading accuracy (\%). ``Content'' = \talker after Stage~1 and the SFT round on teacher speech (\cref{tab:stage2}), before expressive training; ``Deployed'' = after all expressive rounds. One minority item $\approx$ 0.5 point.}
\label{tab:poly}
\begin{tabular}{llcc}
\toprule
\talker & Decoder & Common & Minority \\
\midrule
Content & earlier decoder (fine-tuned DiT) & 97.2 & 91.6 \\
Content & deployed decoder, 2 steps & 97.6 & 90.1 \\
Deployed (Stage 2) & deployed decoder, 2 steps & 95.7 & 88.6 \\
Deployed (Stage 2) & deployed decoder, 4 steps & 96.3 & 87.6 \\
\midrule
Codec \talker (\cref{sec:exp-codec} recipe) & codec decoder & 93.3 & 80.7 \\
\midrule
Real speech (upper bound) & -- & 96.5 & 97.0 \\
\bottomrule
\end{tabular}
\end{table}

The \dec step count does not matter; switching decoders and adding expressive training each cost about 1.5 points on minority readings. The codec-target \talker trained with the same data and recipe as the ``Content'' row is clearly worse (93.3 / 80.7 vs.\ 97.6 / 90.1 with the deployed \dec), consistent with the content gap in \cref{tab:ladder}.

\section{Voice quality of the writability ladder}
\label{app:quality}
\paragraph{Automatic scores.} \Cref{tab:quality} reports, for the same long-reply outputs as \cref{tab:ladder}, predicted naturalness (UTMOS22-strong~\citep{saeki2022utmos}, first 30\,s of each reply, 16\,kHz) and speaker similarity to the voice prompt (CAM++ cosine, same-language prompt). UTMOS is trained mainly on English, so we report it per language and treat the Chinese and Japanese values as less reliable.

\begin{table}[h]
\centering
\small
\caption{Automatic voice quality per target (150 long replies; means over two seeds). Ref.: teacher speech re-encoded into the target and rendered back. All targets except the codec are rendered by the same two-step \dec; the codec uses its own decoder and a speaker embedding of the prompt voice.}
\label{tab:quality}
\begin{tabular}{lccccc}
\toprule
 & \multicolumn{4}{c}{UTMOS $\uparrow$} & Prompt \\
Target & all & zh & en & ja & sim.\ $\uparrow$ \\
\midrule
Teacher speech (Qwen3-Omni) & 4.00 & 3.74 & 4.50 & 3.76 & -- \\
\midrule
$E$, regression & 2.52 & 2.20 & 3.06 & 2.29 & 0.834 \\
\vlang, regression & 2.49 & 2.23 & 3.10 & 2.14 & 0.823 \\
\vlang, flow matching + regression & 2.49 & 2.21 & 3.09 & 2.17 & 0.828 \\
Qwen2-Audio encoder & 2.37 & 2.10 & 2.82 & 2.19 & 0.810 \\
Kimi-Audio encoder & 2.51 & 2.41 & 2.94 & 2.18 & 0.833 \\
Whisper + LLM fine-tuning (run 1) & 2.51 & 2.36 & 2.91 & 2.26 & 0.834 \\
Whisper + ASR fine-tuning (run 1) & 2.50 & 2.33 & 2.85 & 2.31 & 0.832 \\
S3 tokens, 4 per frame & 2.38 & 2.11 & 2.80 & 2.22 & 0.820 \\
Whisper-large-v3 encoder & 2.49 & 2.27 & 2.96 & 2.24 & 0.811 \\
Codec (own decoder) & 2.87 & 2.67 & 3.57 & 2.35 & 0.868 \\
\midrule
Ref.\ S3 / Whisper / Qwen2-Audio / Kimi-Audio & \multicolumn{4}{c}{2.48 / 2.46 / 2.35 / 2.41 (all)} & 0.81--0.83 \\
\bottomrule
\end{tabular}
\end{table}

By these scores, all targets rendered by the two-step \dec sit at 2.4--2.5 UTMOS, close to their own references, whatever their writability; the flow-matching head is not more natural than the regression-only head; and the codec path, with its own decoder, scores higher (2.87).

\paragraph{Two versus four decoder steps.} The \dec is distilled to four steps but deployed at two. \Cref{tab:steps} re-renders the same \talker outputs (seed 0) at four steps. Content does not change (CER within 0.2 points), but UTMOS rises by 0.8--1.0 and prompt similarity by 0.05, above the codec path on both. The automatic naturalness deficit in \cref{tab:quality} is therefore a property of the two-step renderer chosen for latency, not of the targets.

\begin{table}[h]
\centering
\small
\caption{Rendering the same \talker outputs (seed 0) with two or four \dec steps. CER by Qwen3-ASR (zh / en).}
\label{tab:steps}
\begin{tabular}{lcccccc}
\toprule
 & \multicolumn{2}{c}{CER zh / en (\%)} & \multicolumn{2}{c}{UTMOS} & \multicolumn{2}{c}{Prompt sim.} \\
Target & 2 steps & 4 steps & 2 & 4 & 2 & 4 \\
\midrule
\vlang, regression & 1.48 / 1.69 & 1.41 / 1.70 & 2.50 & 3.31 & 0.826 & 0.877 \\
Whisper + LLM fine-tuning (run 1) & 1.05 / 1.70 & 1.06 / 1.71 & 2.49 & 3.51 & 0.831 & 0.882 \\
Kimi-Audio encoder & 1.52 / 1.93 & 1.56 / 1.93 & 2.53 & 3.44 & 0.832 & 0.884 \\
Whisper-large-v3 encoder & 2.48 / 3.45 & 2.51 / 3.62 & 2.45 & 3.46 & 0.803 & 0.855 \\
\bottomrule
\end{tabular}
\end{table}

\paragraph{Listening test.}
\label{app:listen}
Twenty-three volunteers (all native Mandarin speakers; 15 with headphones, 8 with loudspeakers) rated 36 clips for naturalness on a 1--5 scale: six of the long replies (three Chinese, three English), each cut at a pause after 9--14\,s and loudness-normalised, from six systems (\cref{tab:listen}; \talker seed 0). System identity was hidden, clip order was randomised per rater, and each clip had to be played to the end before rating. Raters were volunteers recruited by the authors and told that their ratings would be used in a study of speech synthesis; only the ratings, an optional nickname and the playback device were stored. We report means with 95\% bootstrap intervals (resampling raters and items) and paired differences over rater--item pairs.

\begin{table}[h]
\centering
\small
\caption{Listening test: naturalness MOS (1--5), 23 raters $\times$ 6 replies per system; 95\% bootstrap intervals in brackets.}
\label{tab:listen}
\begin{tabular}{lccc}
\toprule
System & All & zh & en \\
\midrule
Teacher speech (Qwen3-Omni) & 3.86 [3.53, 4.20] & 4.04 & 3.67 \\
\vlang, regression, 4-step \dec & 3.51 [3.17, 3.83] & 3.38 & 3.64 \\
Whisper-large-v3 encoder, 2-step \dec & 3.22 [2.83, 3.59] & 3.07 & 3.36 \\
\vlang, regression, 2-step \dec (deployed setting) & 3.08 [2.63, 3.53] & 2.71 & 3.45 \\
Whisper + LLM fine-tuning (run 1), 2-step \dec & 3.02 [2.66, 3.38] & 2.87 & 3.17 \\
Codec (own decoder) & 1.70 [1.36, 2.08] & 1.52 & 1.87 \\
\bottomrule
\end{tabular}
\end{table}

Three observations follow. (i) The codec path is rated clearly least natural, 1.38 points below \vlang at two steps (paired difference, 95\% interval [1.19, 1.58]), the opposite of its UTMOS ranking. We did not analyse the cause; UTMOS, trained mainly on English, evidently misses what the raters hear in this system. (ii) Targets rendered by the same two-step \dec are close to each other: \vlang and Whisper features do not differ overall ($-0.14$ [$-0.32$, $+0.04$]), although \vlang is rated lower on the Chinese replies ($-0.36$ [$-0.58$, $-0.14$]), and the LLM-fine-tuned encoder is slightly below Whisper ($-0.20$ [$-0.39$, $-0.01$]); these differences are small next to the codec gap, so the more writable targets are not bought with clearly less natural audio, but neither are they more natural. (iii) Four decoder steps are preferred over two ($+0.43$ [$+0.25$, $+0.59$]), mostly in Chinese ($+0.67$) and not clearly in English ($+0.19$). The test is small (six replies), all raters are native Mandarin speakers, and their English ratings separate the teacher from the best synthetic system only weakly ($+0.03$), so the English column should be read with caution.

\paragraph{Distribution of generated \vlang.} Generated \vlang is also close to real \vlang in distribution: in a 256-dimensional PCA of real frames, the Fr\'echet distance between the 350M \talker's frames and the teacher's is 17.3 (two halves of the real frames: 7.0), smaller than for the 4B (43.8) and 32B (32.8) \talker{}s, with mildly reduced per-dimension spread (median std ratio 0.93; 32B: 0.84).

\section{Per-language results and independent recognisers}
\label{app:indep}
\Cref{tab:ladder} reports the writability gap over Chinese and English and scores content with Qwen3-ASR, whose encoder also defines our targets $E$ and \vlang. \Cref{tab:perlang} gives all three languages, and \cref{tab:indep} repeats the evaluation with recognisers that share nothing with our targets: Paraformer-large~\citep{gao2022paraformer} for Chinese and Whisper-large-v3 for English and Japanese, with the same segmentation and text normalisation.

\begin{table}[h]
\centering
\small
\caption{Per-language CER/\% with Qwen3-ASR (the recogniser of \cref{tab:ladder}); values for the \talker are means over two seeds. Gap = \talker minus reference.}
\label{tab:perlang}
\begin{tabular}{lcccccccc}
\toprule
 & \multicolumn{3}{c}{Reference} & \multicolumn{3}{c}{Talker} & \multicolumn{2}{c}{Gap} \\
Target & zh & en & ja & zh & en & ja & zh+en & ja \\
\midrule
$E$, regression & 0.95 & 1.03 & 4.57 & 1.62 & 1.90 & 2.99 & +0.77 & $-$1.58 \\
\vlang, regression & 0.95 & 1.03 & 4.57 & 1.25 & 1.62 & 4.52 & +0.44 & $-$0.05 \\
Qwen2-Audio encoder & 1.19 & 1.44 & 15.35 & 1.36 & 2.03 & 13.87 & +0.38 & $-$1.48 \\
Kimi-Audio encoder & 0.93 & 0.79 & 6.36 & 1.43 & 1.80 & 5.14 & +0.75 & $-$1.22 \\
Whisper + LLM fine-tuning (run 1) & 0.91 & 0.83 & 5.61 & 1.15 & 1.62 & 4.16 & +0.51 & $-$1.45 \\
Whisper + ASR fine-tuning (run 1) & 0.86 & 0.83 & 5.14 & 1.76 & 2.31 & 3.87 & +1.19 & $-$1.27 \\
\midrule
S3 tokens, 4 per frame & 0.92 & 0.82 & 4.56 & 2.40 & 3.18 & 5.54 & +1.92 & +0.98 \\
Whisper-large-v3 encoder & 0.93 & 0.75 & 5.01 & 2.69 & 3.43 & 5.30 & +2.22 & +0.29 \\
Codec (Qwen3-TTS 12.5\,Hz) & 0.88 & 0.70 & 4.26 & 3.59 & 3.70 & 6.34 & +2.85 & +2.08 \\
\bottomrule
\end{tabular}
\end{table}

\begin{table}[h]
\centering
\small
\caption{The same systems scored by independent recognisers (Paraformer-large for zh, Whisper-large-v3 for en and ja); per-reply error capped at 30\% (see text). Values for the \talker are means over two seeds; the zh+en gap is given with its range over seeds.}
\label{tab:indep}
\begin{tabular}{lcccccccc}
\toprule
 & \multicolumn{3}{c}{Reference} & \multicolumn{3}{c}{Talker} & \multicolumn{2}{c}{Gap} \\
Target & zh & en & ja & zh & en & ja & zh+en & ja \\
\midrule
Qwen2-Audio encoder & 2.75 & 1.95 & 14.51 & 2.86 & 3.65 & 13.62 & +0.91 [0.80, 1.01] & $-$0.89 \\
Whisper + LLM fine-tuning (run 1) & 1.80 & 0.86 & 6.26 & 2.07 & 2.45 & 4.17 & +0.93 [0.64, 1.22] & $-$2.09 \\
Kimi-Audio encoder & 1.72 & 0.85 & 6.30 & 2.35 & 2.11 & 4.88 & +0.95 [0.90, 1.00] & $-$1.42 \\
$E$, regression & 1.81 & 0.94 & 4.70 & 3.00 & 2.28 & 3.06 & +1.26 [1.16, 1.36] & $-$1.65 \\
\vlang, regression & 1.81 & 0.94 & 4.70 & 2.52 & 2.83 & 4.99 & +1.30 [0.60, 1.99] & +0.28 \\
Whisper + ASR fine-tuning (run 1) & 1.73 & 0.87 & 5.63 & 2.67 & 2.81 & 4.08 & +1.43 [1.28, 1.59] & $-$1.55 \\
\midrule
Whisper-large-v3 encoder & 1.67 & 0.87 & 5.28 & 3.73 & 4.34 & 5.29 & +2.76 [2.69, 2.83] & +0.01 \\
S3 tokens, 4 per frame & 1.81 & 0.93 & 5.32 & 4.66 & 5.74 & 6.56 & +3.83 [3.62, 4.03] & +1.23 \\
Codec (Qwen3-TTS 12.5\,Hz) & 1.46 & 0.72 & 4.04 & 6.48 & 6.50 & 6.71 & +5.39 [5.14, 5.65] & +2.67 \\
\bottomrule
\end{tabular}
\end{table}

\paragraph{Independent recognisers.} The two groups of \cref{tab:ladder} remain separated: every understanding-space run stays below every Whisper, S3 or codec run (worst +1.99, best +2.69), and the gaps of the token targets grow (codec +5.4). The first run of the controlled pair keeps its order (LLM fine-tuning +0.93, ASR fine-tuning +1.43, original Whisper +2.76), with a smaller difference between the two fine-tunes (0.50 instead of 0.68); the second run is reported in \cref{tab:ctl}. The order \emph{inside} the understanding group is not preserved: our own $E$ and \vlang are no longer the most writable, and one \vlang seed is at +1.99. We therefore claim the separation between groups, not a ranking within the understanding group. Whisper as a recogniser fails on four long English replies (two of \vlang seed 0, two of LLM fine-tuning seed 0), where it reports 80--135\% error on audio that Qwen3-ASR scores at 3--11\%; we cap per-reply error at 30\% for all systems, and without the cap the two affected gaps become +1.83 and +1.71, still below every token run.

\paragraph{Japanese.} In Japanese the gap is not informative: with either recogniser most \talker{}s score \emph{below} their own reference, because re-encoded teacher speech is itself poorly recognised (4--6\% for most targets and about 15\% for the Qwen2-Audio encoder, which was not trained for Japanese). A target can thus have a small or negative gap and still be a poor choice: the Qwen2-Audio encoder has the smallest zh+en gap in \cref{tab:ladder} but 13.9\% Japanese CER, worse than the codec (6.3\%). Among targets with a usable reference, S3 and codec tokens remain the worst in absolute Japanese CER and the only ones with a clearly positive gap under both recognisers. We therefore restrict the writability claim to Chinese and English and recommend reporting absolute error next to the gap.

\paragraph{A public test set of short sentences.}
\label{app:fleurs}
The long replies are in-domain text spoken by the teacher. As an out-of-domain check we repeat the evaluation on FLEURS~\citep{conneau2023fleurs} test sentences, which were not used in any of our training runs: 100 sentences per language (Mandarin, English, Japanese; one recording per sentence, 5--20\,s), using the human recordings for the references and the same voice prompts as before for the \talker{}s (\cref{tab:fleurs}). These are read sentences from many speakers and recording conditions with numerals and names; the human recordings themselves score 4.7 / 4.2 / 3.4\% (zh / en / ja) with Qwen3-ASR.

\begin{table}[h]
\centering
\small
\caption{FLEURS test sentences (100 per language). Left: Qwen3-ASR; right: independent recognisers (Paraformer-large for zh, Whisper-large-v3 for en; uncapped). Values for the \talker are means over two seeds; gap = \talker minus reference, zh+en.}
\label{tab:fleurs}
\begin{tabular}{lcccccccc}
\toprule
 & \multicolumn{5}{c}{Qwen3-ASR} & \multicolumn{3}{c}{Independent} \\
 & Ref. & \multicolumn{3}{c}{Talker} & Gap & Ref. & Talker & Gap \\
Target & zh+en & zh & en & ja & zh+en & zh+en & zh+en & zh+en \\
\midrule
Kimi-Audio encoder & 5.90 & 4.90 & 3.83 & 6.46 & $-$1.54 & 7.11 & 5.79 & $-$1.31 \\
Whisper + LLM fine-tuning (run 1) & 5.52 & 5.03 & 4.11 & 5.74 & $-$0.95 & 7.28 & 5.85 & $-$1.43 \\
Whisper + ASR fine-tuning (run 1) & 5.98 & 5.58 & 4.31 & 5.80 & $-$1.04 & 7.87 & 6.53 & $-$1.33 \\
Qwen2-Audio encoder & 5.89 & 5.60 & 4.31 & 17.41 & $-$0.93 & 8.04 & 6.88 & $-$1.15 \\
\vlang, regression & 6.07 & 5.93 & 4.28 & 7.00 & $-$0.96 & 8.07 & 6.42 & $-$1.65 \\
$E$, regression & 6.07 & 5.69 & 4.63 & 6.36 & $-$0.91 & 8.07 & 6.68 & $-$1.39 \\
Whisper-large-v3 encoder & 5.55 & 6.32 & 5.10 & 6.69 & +0.16 & 7.42 & 7.14 & $-$0.28 \\
\midrule
Codec (Qwen3-TTS 12.5\,Hz) & 4.84 & 9.70 & 7.85 & 9.76 & +3.94 & 6.33 & 13.17 & +6.84 \\
S3 tokens, 4 per frame & 5.98 & 10.63 & 8.59 & 11.08 & +3.63 & 7.45 & 14.39 & +6.94 \\
\bottomrule
\end{tabular}
\end{table}

Two results of the long-reply evaluation carry over and one does not. (i) Codec and S3 tokens are again far behind: their \talker{}s make 1.5--2 times as many errors as the encoder-space \talker{}s in Chinese and English with both recognisers, and are also the worst in Japanese apart from the Qwen2-Audio encoder, although the codec again has the best reference. (ii) The Qwen2-Audio encoder again fails in Japanese. (iii) The separation between Whisper and the audio-LLM encoders does \emph{not} carry over: Whisper features are only 0.3--1.4 points worse in absolute error than the encoder spaces and their gap is near zero, and in the first run of the controlled pair LLM fine-tuning is only 0.4--0.7 points better than ASR fine-tuning, with similar gaps. On these sentences most \talker{}s score \emph{below} their references, because the references inherit the accents and recording conditions of the human speakers while the \talker{}s speak with a clean prompt voice; the gap is therefore less informative here than absolute error. We conclude that the disadvantage of token targets is robust to the test domain, whereas the difference between off-the-shelf Whisper and the other encoder spaces is so far established only for long replies.

\section{Controlled fine-tune: details}
\label{app:ctl}
\paragraph{Data.} Both arms use the same 1.42M transcribed utterances (zh/en/ja, 1--28\,s, about 2.4k\,h of unique audio), drawn from the pool that also supplies the \talker's training items; about 300k of these utterances (610\,h) are also \talker training items, and the 150 test replies are excluded. Utterances are packed by language into windows of at most 29.5\,s (362k windows); 300 windows are held out.

\paragraph{Training.} Both arms start from Whisper-large-v3 and run 40k steps of 16 windows with AdamW ($\beta$ = 0.9, 0.98; weight decay 0.01; gradient clipping 1.0). The encoder is frozen for the first 4k steps, then trained with learning rate $5\times10^{-5}$ (500 warm-up steps, cosine decay to 10\%). \emph{ASR arm:} Whisper's own decoder is fully fine-tuned (learning rate $2\times10^{-5}$) with cross-entropy on the transcript. \emph{LLM arm:} encoder frames are stacked in pairs (25\,Hz), mapped by a two-layer MLP (learning rate $5\times10^{-4}$) into Qwen3-1.7B, whose base weights are frozen and adapted with LoRA (rank 64, all attention and MLP projections, learning rate $2\times10^{-4}$); the loss is cross-entropy on the transcript after a fixed transcription prompt. Both arms use the final checkpoint; no checkpoint selection is involved. Features are then extracted, and adapters, references and \talker{}s trained, exactly as for the Whisper, Qwen2-Audio and Kimi-Audio encoders.

\paragraph{Seeds.} Each arm was fine-tuned twice with different seeds (data order and, in the LLM arm, the initialisation of the projector and LoRA weights), and each resulting encoder received its own features, adapter, reference and two \talker seeds. \Cref{tab:ctl} lists the runs separately. Within a run the two \talker seeds differ by 0.01--0.41 points of gap; between runs of the same arm the mean gap differs by 0.32 (ASR arm) and 0.29 (LLM arm).

In both runs the two arms recognise the held-out speech about equally well (the original Whisper's higher Chinese error partly reflects transcript conventions of our data), reconstruct about equally well, and have moved by a similar amount in weight space; the last is only a coarse description and does not show that the encoders changed in the same way. Both arms are far more writable than the original Whisper in both runs. Between the arms, the LLM arm has the smaller gap in both runs, clearly in the first (+0.51 vs.\ +1.19) and marginally in the second (+0.80 vs.\ +0.87); with the independent recognisers the difference is 0.50 in the first run and 0.20 in the second. With two runs per arm and a between-run spread of 0.3, the data do not establish an effect of the reader. The experiment also does not separate the contributions of the LLM's size, its pre-training, the projector or the tokenisation, and a quarter of the fine-tuning utterances are also \talker training items, so part of the improvement over Whisper may be specific to that overlap.

\begin{table}[h]
\centering
\small
\caption{Controlled fine-tune, two runs per arm. ASR error on the 300 held-out windows (greedy decoding; CER for zh and ja, WER for en). Weight change: $\lVert W-W_0\rVert/\lVert W_0\rVert$ over all encoder parameters. Gaps: zh+en, mean over two \talker seeds (the two seeds in brackets), with Qwen3-ASR and with the independent recognisers of \cref{tab:indep}.}
\label{tab:ctl}
\resizebox{\textwidth}{!}{\begin{tabular}{lcccccccc}
\toprule
 & \multicolumn{3}{c}{ASR error (\%)} & Weight & Ref. & \multicolumn{2}{c}{Gap} \\
Encoder & zh & en & ja & change & zh+en & Qwen3-ASR & indep. \\
\midrule
Whisper-large-v3 (original) & 14.1 & 6.9 & 9.1 & -- & 0.84 & +2.22 [2.12, 2.32] & +2.76 \\
+ ASR fine-tuning (own decoder), run 1 & 5.1 & 6.5 & 5.0 & 9.6\% & 0.85 & +1.19 [1.12, 1.26] & +1.43 \\
+ ASR fine-tuning (own decoder), run 2 & 5.1 & 6.7 & 4.9 & 9.6\% & 0.95 & +0.87 [0.66, 1.07] & +1.10 \\
+ LLM fine-tuning (Qwen3-1.7B reader), run 1 & 5.3 & 5.7 & 6.6 & 9.8\% & 0.87 & +0.51 [0.51, 0.52] & +0.93 \\
+ LLM fine-tuning (Qwen3-1.7B reader), run 2 & 5.1 & 5.9 & 6.2 & 9.8\% & 0.88 & +0.80 [0.76, 0.84] & +0.90 \\
\bottomrule
\end{tabular}}
\end{table}

\section{A second training budget}
\label{app:budget}
To test whether the ladder reflects slower convergence of token targets, we retrained three \talker{}s from scratch for 120k steps, three times the budget of \cref{tab:ladder}, with the same data, recipe and seed 0 and the cosine schedule stretched to 120k steps (\cref{tab:budget}). Each target was run once, and intermediate checkpoints are taken at a high learning rate, so only the final column is comparable with the original budget.

\begin{table}[h]
\centering
\small
\caption{Second training budget (120k-step schedule, one seed). zh / en CER (\%) and, in brackets, the gap to the reference (zh+en). ``40k budget'': the runs of \cref{tab:ladder} (two-seed mean).}
\label{tab:budget}
\resizebox{\textwidth}{!}{\begin{tabular}{lcccccc}
\toprule
 & Ref. & 40k budget & \multicolumn{4}{c}{120k-step schedule, checkpoint at} \\
Target & zh+en & (gap) & 30k & 40k & 80k & 120k \\
\midrule
\vlang, regression & 0.99 & +0.44 & 2.77 / 4.54 (+2.67) & 1.96 / 1.85 (+0.92) & 1.32 / 3.32 (+1.33) & 1.69 / 1.55 (\textbf{+0.63}) \\
S3 tokens, 4 per frame & 0.87 & +1.92 & 2.98 / 5.06 (+3.15) & 2.77 / 3.73 (+2.38) & 2.93 / 3.68 (+2.44) & 2.50 / 3.96 (\textbf{+2.36}) \\
Codec (Qwen3-TTS 12.5\,Hz) & 0.79 & +2.85 & 4.14 / 4.16 (+3.36) & \multicolumn{3}{c}{diverged (see text)} \\
\bottomrule
\end{tabular}}
\end{table}

\emph{\vlang.} The final gap (+0.63) is not better than under the original budget (+0.30 and +0.59 for the two seeds); the held-out regression loss ends at 0.251, against 0.223 and 0.242 for the two original runs. \emph{S3 tokens.} The held-out token loss keeps falling (2.01, 1.36 and 1.25 at 40k, 80k and 120k steps; 2.38 for an original run), but the CER of generated speech does not follow it and the final gap (+2.36) is no smaller than before (+1.92). \emph{Codec.} With the unchanged peak learning rate of $3\times10^{-4}$ the codec \talker diverged at about 32k steps (training loss on the first codebook from 0.4 to 18, without recovery). Resuming from the 30k checkpoint with half the learning rate, a fresh optimiser and the same schedule lowered the held-out loss further and diverged again at about 35k steps. In both cases the training loss was by then well below the held-out loss (0.24 vs.\ 0.75). We did not tune the codec recipe further and report its last stable checkpoint. Under this budget, then, none of the three targets improves on its 40k-step result and their order is unchanged; with one seed per target, and with a codec run that could not be completed, this is evidence against slow convergence as the explanation, not a measurement of the gaps at convergence.

\section{The codec's continuous latent}
\label{app:cq}
The Qwen3-TTS tokenizer's decoder first maps the 16 code layers of a frame to one 512-dimensional vector (the output of its own quantizer) and synthesises audio from the sequence of these vectors. Target (d$'$) of \cref{tab:ladder} is this vector. The \talker is the codec \talker of row (d) with the token embeddings, softmax head and depth transformer replaced by a linear input layer and a per-frame regression head (mean squared error on standardised vectors, input noise 0.5 during training, as for $E$ and \vlang; 258M trainable parameters), and with the same items, speaker-embedding condition, optimiser, 40k steps and audio exposure. At 6.25\,Hz two consecutive vectors are stacked into one 1024-dimensional frame. Generated vectors are passed to the same decoder, bypassing its quantizer; for real recordings this reproduces the codec's output exactly, so the reference is that of row (d).

\begin{table}[h]
\centering
\small
\caption{The codec as discrete and as continuous target (150 long replies; CER/\% with Qwen3-ASR; UTMOS and speaker similarity to the prompt as in \cref{app:quality}). All rows are two-seed means; the gaps of the two latent seeds are +0.94 and +0.98 at 12.5\,Hz and +1.05 and +1.15 at 6.25\,Hz.}
\label{tab:cq}
\begin{tabular}{lcccccc}
\toprule
Target & zh & en & ja & Gap zh+en & UTMOS & SIM \\
\midrule
Codec tokens, 12.5\,Hz (sampled) & 3.59 & 3.70 & 6.34 & +2.85 & 2.87 & 0.87 \\
Codec latent, 12.5\,Hz (regressed) & 1.79 & 1.71 & 3.34 & +0.96 & 2.51 & 0.84 \\
Codec latent, 6.25\,Hz (regressed) & 1.96 & 1.82 & 3.98 & +1.10 & 2.28 & 0.76 \\
\midrule
\vlang, regression & 1.25 & 1.62 & 4.52 & +0.44 & 2.49 & 0.82 \\
\bottomrule
\end{tabular}
\end{table}

With the codec's information, decoder and reference held fixed, replacing token prediction by regression of the latent removes about two thirds of the gap (\cref{tab:cq}). The independent recognisers of \cref{tab:indep} are less favourable to the latent (two-seed means, per-reply error capped at 30\%): 3.78 / 2.61 / 3.69 (zh / en / ja) at 12.5\,Hz and 5.67 / 2.91 / 4.64 at 6.25\,Hz against a reference of 1.46 / 0.72 / 4.04, i.e.\ zh+en gaps of +2.10 (seeds: +2.21, +2.00) and +3.20 (+3.17, +3.23). This is still far below the codec tokens (+5.39) but above every encoder-space run (+0.9--1.3, worst run +1.99) and at the level of Whisper features (+2.76) and S3 tokens (+3.83); the increase is mostly in Chinese under Paraformer. With the latent, therefore, the size of the gap depends on the recogniser, and only the comparison with the codec's own tokens is the same under both. Sampling temperature does not explain the difference between tokens and latent: at temperature 0.7 instead of 0.9 the token \talker (seed 0) scores 3.53 / 3.19 (zh / en) against 3.48 / 3.59. The price is acoustic: the regressed latent has lower UTMOS than the sampled tokens, and at 6.25\,Hz also lower speaker similarity, as expected from a mean-seeking objective on a representation that carries timbre and fine acoustic detail; we did not run a listening test on these systems. Because continuous targets are written by regression and discrete ones by sampling, the comparison is between target--head pairs and does not show that discrete tokens are harder for every generator.

\section{A text-aware low-rate tokenizer}
\label{app:tadi}
TaDiCodec~\citep{wang2025tadicodec} is a 6.25\,Hz single-codebook tokenizer ($2^{14}$ codes) designed to reduce the reconstruction--generation gap; its diffusion decoder is conditioned on the tokens, a voice prompt and the \emph{text} of the utterance. We evaluated it as a ninth target with the released weights and decoder (32 steps, guidance 2.0), the same voice prompts, and a \talker identical to the S3 one except that each frame is a single token (no in-frame predictor), trained on the same items for 40k steps with two seeds.

\emph{Protocol changes.} The decoder does not handle our long replies in one pass (the one two-minute reply we tried came back unintelligible), so both the reference and the generated tokens are decoded in chunks of at most 20\,s, each with its own text. For the reference, the teacher recording is cut at pauses and the text of each chunk is obtained by aligning a transcript of the chunk with the reply text; for generated tokens the chunk text is the span covered by the \talker's reading cursor.

\begin{table}[h]
\centering
\small
\caption{TaDiCodec as a target (150 long replies, CER/\%, Qwen3-ASR). \talker rows: mean of two seeds.}
\label{tab:tadi}
\begin{tabular}{lcccc}
\toprule
 & zh & en & ja & zh+en \\
\midrule
Reference, decoder reads the text & 3.98 & 2.97 & 9.72 & 3.48 \\
Reference, decoder without text & 96.84 & 98.43 & 87.55 & 97.64 \\
\talker, decoder reads the text & 7.07 & 8.00 & 13.36 & 7.53 \\
\talker, decoder without text & 97.03 & 99.90 & 87.84 & 98.46 \\
\bottomrule
\end{tabular}
\end{table}

Two observations follow (\cref{tab:tadi}). First, without the text the decoder produces no intelligible speech from the tokens of real recordings (above 87\% error in every language): at this bit rate the spoken content is supplied by the text at decoding time and not by the tokens. A reference and a gap for TaDiCodec therefore measure the decoder's reading of the text together with the tokens, which is why we do not place it in \cref{tab:ladder}; it also means that a listener cannot read the content back from these tokens, as the LLM does with \vlang (\cref{sec:exp-loop}). Second, even with the text, the \talker's tokens are decoded with 7.53\% error against a reference of 3.48\% (+4.06; the two seeds give +4.55 and +3.57), a larger gap than for any target in \cref{tab:ladder}; the \talker's held-out token loss stays at 7.0\,nats in both runs (uniform: 9.7). This comparison is outside the tokenizer's intended use in three ways, which may all work against it: the replies are much longer than its training utterances and are decoded in chunks, the chunk texts are aligned automatically, and its own text-to-speech models predict the tokens with a pretrained LLM rather than our 350M \talker. Its English reference here (2.97) is close to the reconstruction error its authors report (3.02); its Chinese reference (3.98) is above theirs (1.11), and cutting the recordings into shorter chunks of 4--10\,s does not explain this (5.04 / 2.75 / 9.62 for zh / en / ja), so chunk-boundary and text-alignment errors on our conversational replies probably contribute.

\end{document}